\documentclass{article}
\usepackage{spconf,amsmath,graphicx}
\usepackage{enumitem}
\usepackage{subcaption}
\usepackage{multirow}
\usepackage{booktabs}
\usepackage{stfloats}
\usepackage{makecell}
\usepackage{cite}
\usepackage{color,soul}
\usepackage{float}
\setlist{nosep, leftmargin=14pt}
\title{Enhancing Neural Network-Based CFD Prediction Through Synthetic Vascular Data Augmentation}

\name{\parbox{\textwidth}{
		\centering
		Alankar Agarwal$^{\star\ddagger}$, Yann Favennec$^{\star}$, Christophe Josset$^{\star}$, Nicolas Baudin$^{\star}$, Debarghya Banerjee$^{\star}$, \\
		Anass Nouri$^{\circ}$, Nesrin Mansouri$^{\ddagger}$, Romain Bourcier$^{\ddagger}$, Laurence Rouet$^{\dagger}$, Florent Autrusseau$^{\star \ddagger}$
}}
\address{$^{\star}$ Polytech'Nantes, LTEN, U-6607, rue Ch. Pauc, 44306, Nantes, France\\
	$^{\ddagger}$  Nantes Université, CHU de Nantes, CNRS, INSERM, l'institut du thorax, F-44000 Nantes, France\\
	$^{\circ}$ Setime Lab., Univ. Ibn Tofail, Morocco and Univ. Caen Normandie, ENSICAEN, GREYC, France\\
	$^{\dagger}$ Siemens Healthineers, Courbevoie, France}

\makeatletter
\def\bstctlcite#1{%
	\@bsphack
	\@for\@citeb:=#1\do{%
		\edef\@citeb{\expandafter\@firstofone\@citeb}%
		\if@filesw
		\immediate\write\@auxout{\string\citation{\@citeb}}%
		\fi
	}%
	\@esphack
}
\makeatother

\begin{document}
	
	\bstctlcite{IEEEexample:BSTcontrol}
	
	\maketitle
	
	\begin{abstract}
		Although AI-based tools are already available -and quite effective- to assist neuroradiologists in aneurysm detection, predicting aneurysm formation, growth, and potential rupture remains a major challenge. Computational fluid dynamics (CFD) provides valuable insights into the hemodynamic conditions within aneurysms, particularly the stresses exerted on the arterial wall, which may help clinicians assess the risk of aneurysm progression. However, CFD simulations are computationally expensive and time-consuming, limiting their routine clinical application. Neural networks offer a promising alternative by enabling rapid prediction of hemodynamic parameters, but their training is often hindered by the limited availability of annotated medical data and corresponding CFD simulations. To address this limitation, we propose a synthetic cerebral vascular tree model to generate additional training data. We investigate whether a dedicated data augmentation strategy based on this model can improve the performance of neural networks in estimating CFD-derived hemodynamic parameters.
		
	\end{abstract}
	
	
	\section{Introduction}
	\label{sec:intro}

	\begin{figure*}[ht!]
		\centering
		\centerline{\includegraphics[width=.6\textwidth]{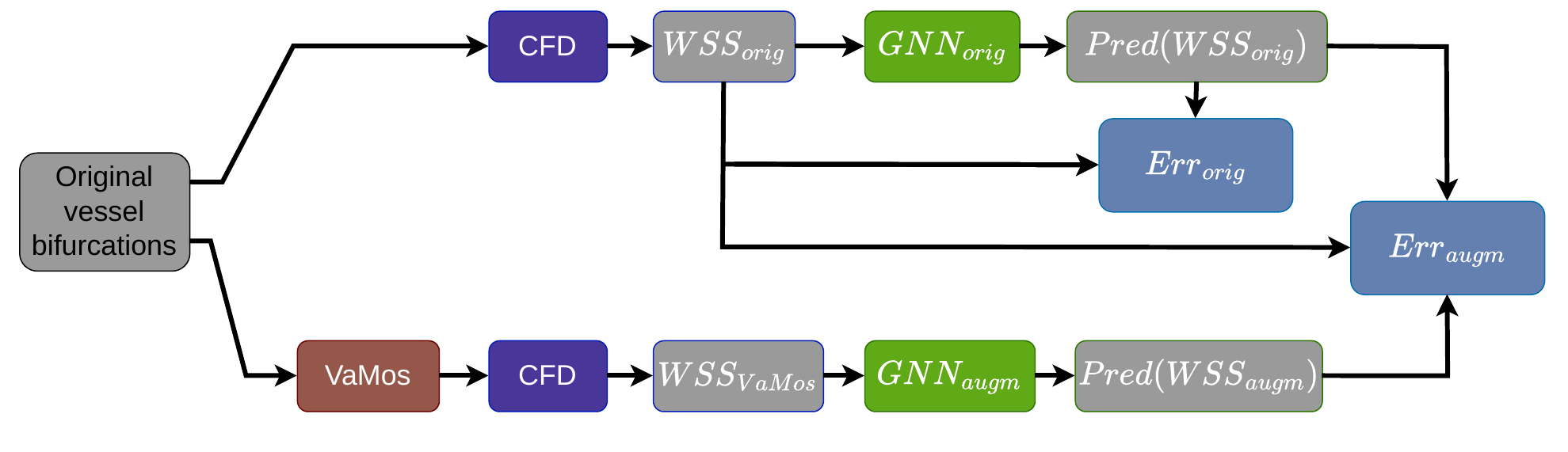}}
		\caption{Proposed methodology: The GNN is either trained on ground truth bifurcations or from synthetically generated version, or, ultimately, from the augmented dataset (GT+synthetic).}
		\label{fig:Methodo}
	\end{figure*}
	
	Intracranial aneurysms (ICAs) are localized dilations of cerebral arteries that form blood-filled sacs. More than 90\% are located on the Circle of Willis (CoW), a ring-like arterial structure at the base of the brain. Most are saccular aneurysms developing at arterial bifurcations. Generally asymptomatic, ICAs may remain undetected for years, but the rupture, causing an aneurysmal subarachnoid hemorrhage remains a life-threatening condition, with a one-month case fatality rate of approximately 35\% in pooled population-based studies. Among survivors, long-term consequences may include cognitive impairment, reduced quality of life, and difficulties with social and occupational reintegration~\cite{Ziebart2024,Asikainen2024}. 
	
	When detected before rupture, ICAs can be treated using several therapeutic approaches. One common endovascular technique is coil embolization, in which metallic coils are delivered into the aneurysm sac via a catheter to promote clot formation, reduce intra-aneurysmal blood flow, and prevent rupture.
	Clinical management therefore requires not only timely detection but also reliable assessment of aneurysm growth and rupture risk. Numerous studies have investigated automatic ICA detection and characterization, often using deep learning. Computational Fluid Dynamics (CFD) is also widely used to assess aneurysm progression and rupture risk by characterizing intra-aneurysmal hemodynamics. CFD provides clinically relevant parameters, including blood pressure, flow velocity, wall shear stress (WSS), and oscillatory shear index (OSI), which can help neuroradiologists assess aneurysm instability and guide treatment decisions.
	Despite these advances, deep learning models remain highly dependent on large, representative training datasets. This is a major limitation for ICAs, as obtaining clinical images and corresponding hemodynamic simulations is challenging.
	
	To address this limitation, we leverage a synthetic cerebral vasculature model~\cite{IEEE-TMI2025}, henceforth abbreviated as \textit{VaMos}, to expand training datasets and generate diverse vascular geometries and associated images at scale. This approach aims to mitigate the scarcity of clinical data and provide varied anatomical configurations for neural network training.
	
	Several studies have explored neural networks for predicting CFD-derived quantities in arterial geometries, primarily using simplified aneurysm models~\cite{Rahma_SpringerNature_2023}, with fewer studies considering clinically derived geometries~\cite{Ishida_2021}. Despite extensive research on CFD-based ICA characterization, neural network prediction of intra-aneurysmal blood flow remains comparatively underexplored. Our work investigates the potential of synthetic vascular models for training deep learning approaches to predict hemodynamics at cerebral bifurcations.
	
	Neural networks have also been investigated to accelerate CFD simulations based on classical numerical methods, including the Navier–Stokes equations and the Lattice Boltzmann Method (LBM). Applications include coronary arteries~\cite{Su_CIBM_2020}, vascular stenoses, and simplified arterial bifurcations~\cite{Suk_2022,Suk_CIBM_2024}.
	
	More recently, the authors of~\cite{Aneumo,AneumoBench} introduced a large dataset of synthetic aneurysmal bifurcations to train a Deep Learning architecture (DeepONet-SwinT) for predicting CFD-derived pressure and velocity fields. Incorporating synthetic data substantially improved prediction performance, but geometry generation requires manual intervention, limiting scalability and automation.
	
	An alternative approach, proposed in~\cite{AneuG-Flow}, uses a generative neural network~\cite{AneuG} to create synthetic aneurysm geometries for training CFD surrogate models, improving prediction accuracy and computational efficiency. Both approaches rely on large synthetic datasets, containing 10,660 geometries in~\cite{Aneumo} and 14,730 in~\cite{AneuG-Flow}. However, the former requires substantial manual effort to construct geometries, while the latter relies on training a generative model that itself requires a large collection of annotated examples.

	In this work, we propose an alternative approach based on a synthetic cerebral vascular model designed to reproduce the appearance of clinical acquisitions (either MRI, CT angiography -CTA- or 3D Rotational Angiography -3DRA-). Using mathematical morphology, convolution-based operations, and three-dimensional geometric fitting, we generate multiple anatomically plausible variations of a given arterial bifurcation. Furthermore, ICAs can be synthetically introduced at selected bifurcations, enabling the generation of diverse vascular geometries with and without aneurysms.
	
	Finally, we build upon the approach presented in~\cite{LaBGATr} to predict WSS from the generated vascular data. We investigate whether incorporating synthetic data into the training process improves prediction accuracy and assess the potential benefits of this strategy for accelerating hemodynamic characterization within CoW bifurcations.

	\section{Material and methods}
	\label{sec:MandM}
	
	Our methodology relies on three complementary components: \textit{i)} computational fluid dynamics estimation using the Lattice Boltzmann Method (LBM), \textit{ii)} a graph neural network (GNN) to predict hemodynamic quantities, and \textit{iii)} an advanced synthetic model of the cerebral vascular tree for data augmentation. These three components are described in the following subsections.
	
	Figure~\ref{fig:Methodo} illustrates the overall pipeline. The GNN is trained to predict WSS using either ground-truth bifurcations or synthetically augmented ones, with WSS estimates obtained from LBM simulations as the reference.

	\subsection{The Lattice Boltzmann Method}
	\label{ssec:LBM}
	In this work, the Lattice Boltzmann Method~\cite{Ohashi2023} is used to model the fluid flow domain. The popular BGK collision model~\cite{qian1992lattice} is implemented in three dimensions using the $D_3Q_{19}$ lattice structure. The simulation is carried out with a blood density of $\rho$ = 1.06 $\frac{g}{cm^3}$ and a dynamic viscosity of $\mu$ = 0.04 $\frac{g}{cm \cdot s}$ \cite{Suk_CIBM_2024}. The inflow velocity is set to $u_{in}$= 10$\frac{cm}{s}$ for the steady-state simulation. A velocity inlet boundary condition is applied at the upstream end, while a pressure outlet boundary condition is defined at the downstream end \cite{hecht2010implementation}. The vessel wall is modeled as rigid, ensuring that the velocity at the lumen wall remains zero throughout the simulation. An interpolated bounce-back scheme is implemented on the vessel wall to enforce the no-slip condition with high accuracy\cite{peng2008comparative}.
	
	\subsection{Vascular Models (VaMos)}
	\label{ssec:VaMos}

	\begin{figure*}[ht!]
		\centering
		\centerline{\includegraphics[width=.8\textwidth]{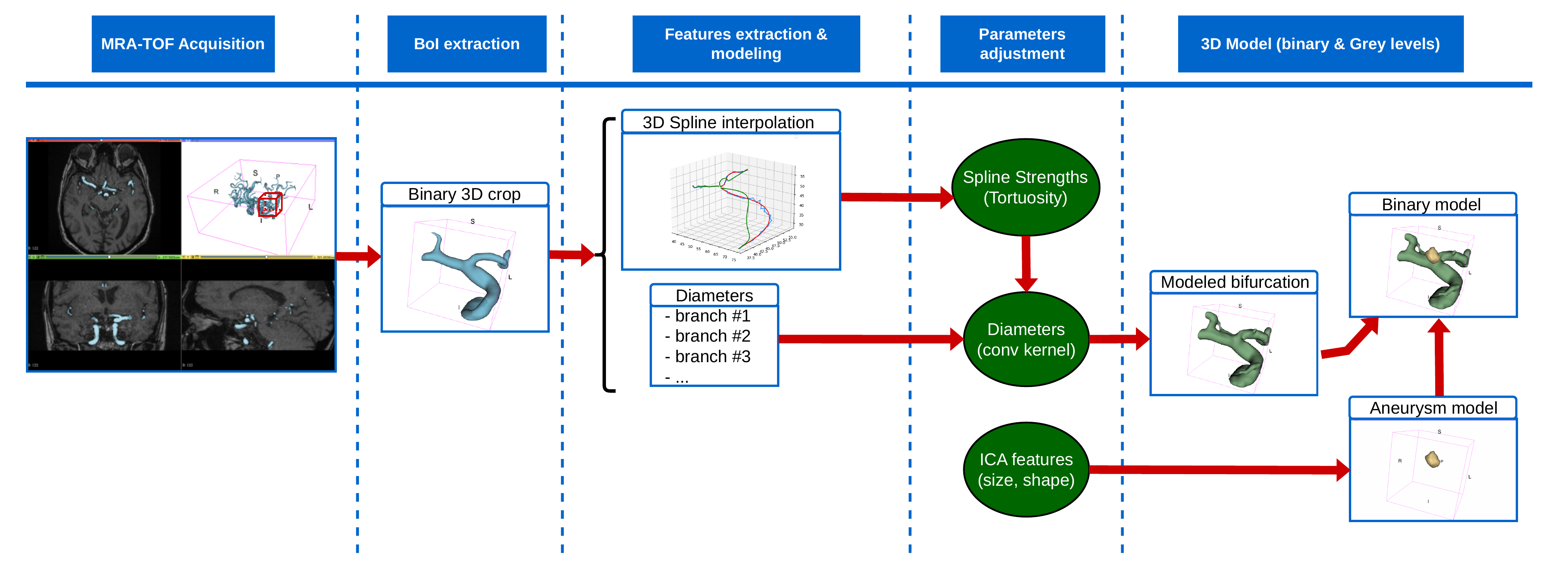}}
		\caption{The \textit{VaMos} Vascular Models applied onto the geometric shape of the vascular tree}
		\label{fig:VaMos}
	\end{figure*}

	We recently introduced \textit{VaMos} (``Vasculature Models'')~\cite{IEEE-TMI2025}, a framework for generating synthetic models of selected Bifurcations of Interest (BoI) from Magnetic Resonance Angiography images. VaMos simultaneously reproduces the cerebral arterial tree and the surrounding background, primarily composed of brain tissue and cerebrospinal fluid. The framework also enables the insertion of synthetic ICAs onto healthy arterial bifurcations, with flexible control over their shape and volume.
	VaMos was initially designed as a data augmentation strategy for training neural networks on sufficiently large and diverse datasets. However, for CFD estimation, only the vascular geometry is required, rather than the surrounding tissues. We therefore adapted VaMos to retain only its geometric modeling capabilities, as illustrated in Fig.~\ref{fig:VaMos}.
	
	The vascular geometry is reconstructed by extracting a 3D morphological skeleton from a binary representation of the arterial bifurcations and deriving its corresponding graph representation. 3D spline functions are then fitted to the individual arteries, and a convolution operation using a deformed spherical kernel is applied to restore their thickness. The green ellipses in Fig.~\ref{fig:VaMos} highlight the different geometric modifications supported by the model.
	For the present study, VaMos was further adapted to either add or remove ICAs from the vascular geometries extracted from 3DRA acquisitions. Since our primary objective is to assess the potential of synthetic data augmentation for image-based CFD estimation, the framework must generate both healthy bifurcations and bifurcations containing an ICA. This capability allows us to investigate the contribution of synthetic vascular geometries to dataset augmentation across both anatomical configurations.

	\subsection{Mesh-based Graph Neural Network}
	\label{ssec:CNN}
	
	Convolutional neural networks are widely employed in pattern recognition and have also been investigated as a means of accelerating computationally expensive tasks. In particular, several studies~\cite{LaBGATr,Suk_CIBM_2024,Suk_2022} have explored mesh-based Graph Neural Networks (GNNs) to substantially reduce the computational cost of CFD simulations. These approaches aim to predict the wall shear stress, as obtained from Navier–Stokes simulations, while significantly reducing inference time. However, previous studies have primarily focused on stenoses and bifurcations with relatively simple geometries.
	
	Our approach differs from~\cite{Suk_CIBM_2024}, where a GNN was trained on 1,000 fully synthetic arterial geometries and evaluated on a real aortic bifurcation acquired using CT angiography. Instead, we construct a training and evaluation dataset combining clinical 3DRA acquisitions with geometries generated using our advanced synthetic vascular tree model. This strategy enables us to investigate the potential of combining real and synthetic data for accelerating CFD-based WSS estimation.
	The efficiency of the GNN-predicted CFD is evaluated through several metrics : The Absolute Error (AE), the Normalized Mean Absolute Error (NMAE) as well as the maximum and mean vertex-wise normed difference (see~\cite{Suk_2022}).
	The following section describes the composition of our training and test datasets.

	\subsection{Image dataset}
	\label{ssec:Dataset}
	
	The 3DRA scans used in this project were sourced from the Interventional Neuroradiology Department at Nantes University Hospital. We had 226 scans, which we used as follows: 174 images formed the training set, 27 were used for validation, and the remaining 25 made up the test set.
	
	For each and every control image, ICAs were generated with various shapes and sizes (see sec.~\ref{ssec:VaMos}). For each iteration of VaMos, all parameters were automatically modified (\textit{i.e.} the arterial radius, their tortuosity, and the angles formed by the daughter branches). 
	Ultimately, the training dataset was almost doubled, 173 extra (synthetic) images were generated.
	
	\section{Results}
	\label{sec:Results}
	
	Thanks to our highly efficient implementation of the LBM, we are able to calculate the WSS on the arterial walls in approximately $65.64$ seconds (on average, across the 25 test images, with a standard deviation of $\sigma=16.81$).
	The GNN, on the other hand, allows us to predict the WSS on the same set of 25 images in $0.0764$ sec. on average (with $\sigma=0.0384$).
	
\begin{figure}[ht!]
		\centering
		\begin{tabular}{c c}
			\includegraphics[width=0.23\columnwidth]{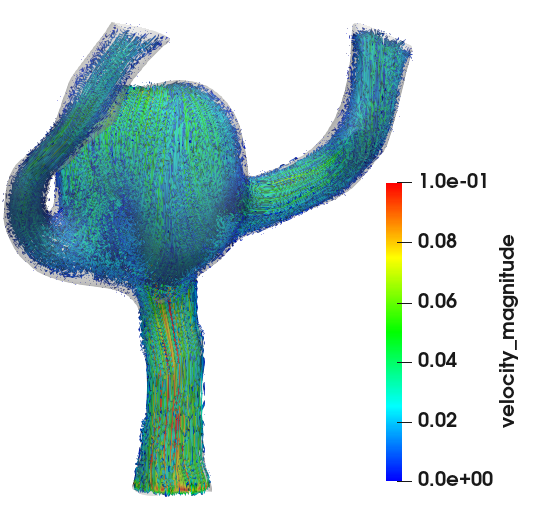} &
			\includegraphics[width=0.19\columnwidth]{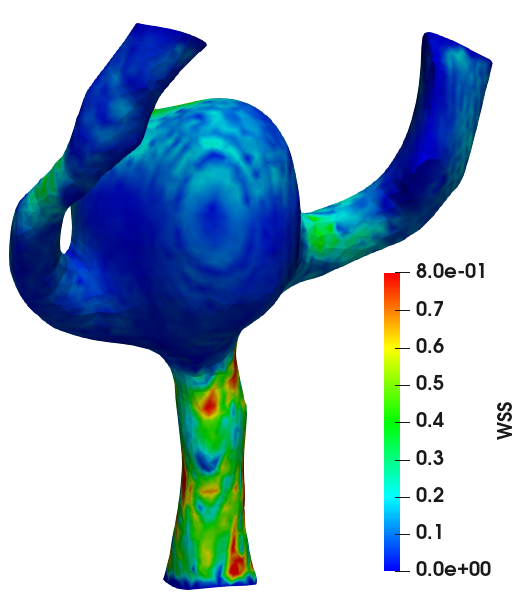} \\
			(a) & (b) \\
			\includegraphics[width=0.34\columnwidth]{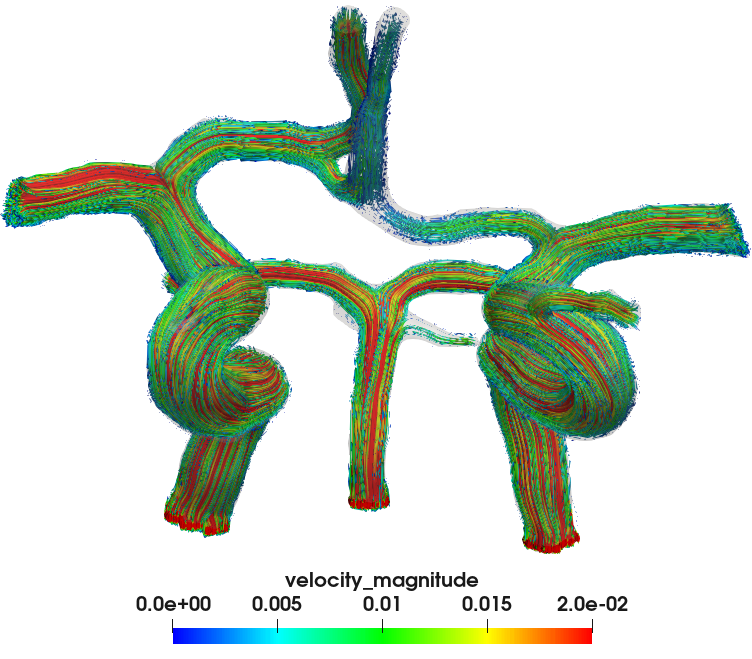} &
			\includegraphics[width=0.34\columnwidth]{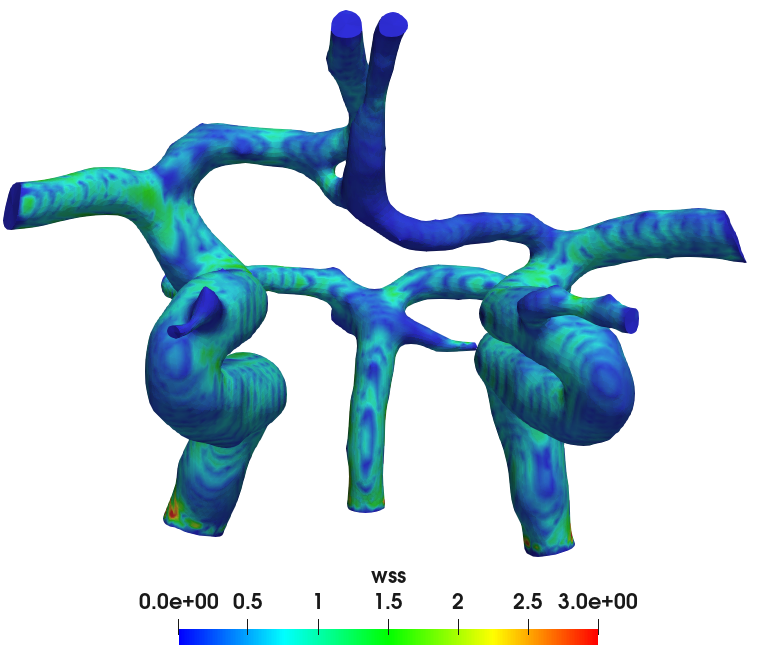} \\
			(c) & (d) 
		\end{tabular}
		\caption{Simulation results of blood flow in single bifurcation (top row) and within a large portion of the CoW (bottom row) showing the \textbf{(a)\&(c) velocity field} and \textbf{(b)\&(d) wall shear stress (WSS)} distribution.}
		\label{fig:wss_comparison}
	\end{figure}

	Figure~\ref{fig:wss_comparison} (top row) shows, for an example of a bifurcation, the velocity fields (a) and the WSS (b). We can observe, on the bottom row, the same estimates (velocity and WSS) but over a much larger portion of the Circle of Willis. 
	The velocity fields illustrate complex flow patterns and velocity variations within the lumen, providing physical insight into local hemodynamics near bifurcations. They also enable WSS computation from velocity gradients using the strain-rate tensor during post-processing.

	\begin{table*}[htbp]
		\centering
		\renewcommand{\arraystretch}{1.4}
		\setlength{\tabcolsep}{6pt}
		\resizebox{\textwidth}{!}{%
			\begin{tabular}{ll ccc ccc ccc ccc}
				\hline
				\multirow{2}{*}{Geometry} & \multirow{2}{*}{Dataset} & \multicolumn{3}{c}{AE (\%)} & \multicolumn{3}{c}{NMAE (\%)} & \multicolumn{3}{c}{$D_{max}$} & \multicolumn{3}{c}{$D_{mean}$} \\
				\cline{3-5} \cline{6-8} \cline{9-11} \cline{12-14}
				& & Mean & Median & 75th & Mean & Median & 75th & Mean & Median & 75th & Mean & Median & 75th \\
				\hline
				\multirow{2}{*}{Un-Oriented}
				& GT       & 31.7 & 26.7 & 33.2 & 0.6 & 0.6 & 0.8 & 0.4804 & 0.4506 & 0.5759 & 0.0088 & 0.0090 & 0.0106 \\
				& GT+Vamos & 27.0 & 24.2 & 26.4 & 0.5 & 0.5 & 0.7 & 0.4552 & 0.4395 & 0.5740 & 0.0073 & 0.0072 & 0.0099 \\
				\hline
				\multirow{2}{*}{Oriented}
				& GT       & 22.7 & 22.6 & 24.4 & 0.5 & 0.4 & 0.5 & 0.4025 & 0.4097 & 0.4918 & 0.0069 & 0.0059 & 0.0077 \\
				& GT+Vamos & 16.9 & 16.3 & 18.2 & 0.4 & 0.3 & 0.4 & 0.3695 & 0.3616 & 0.4119 & 0.0052 & 0.0046 & 0.0062 \\
				\hline
			\end{tabular}%
		}
		\caption{Comparison of GT and GT+Vamos (GNN error metrics) across unoriented and oriented Geometries. Oriented bifurcations have inlets aligned with the positive z-direction, whereas unoriented ones have varying inlet orientations. This affects LBM simulations and potentially reduce GNN prediction accuracy.}
		\label{tab:gt_vamos_comparison}
	\end{table*}
	
\begin{figure}[ht!]
		\centering
		\setlength{\tabcolsep}{2pt}
		\renewcommand{\arraystretch}{0.6}
		
		\begin{tabular}{c c c c}
			\toprule
			\scriptsize\textbf{Sample} &
			\scriptsize\textbf{LBM} &
			\scriptsize\textbf{GT} &
			\scriptsize\textbf{GT+Vamos} \\
			\midrule
			
			3 &
			\includegraphics[width=0.18\columnwidth]{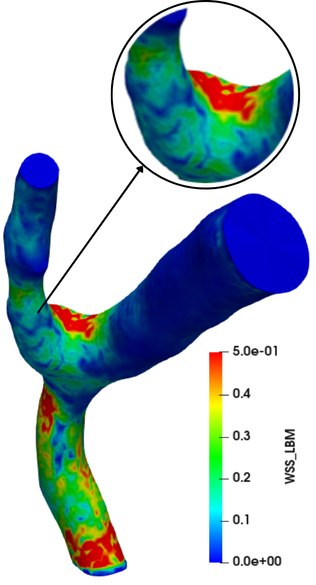} &
			\includegraphics[width=0.18\columnwidth]{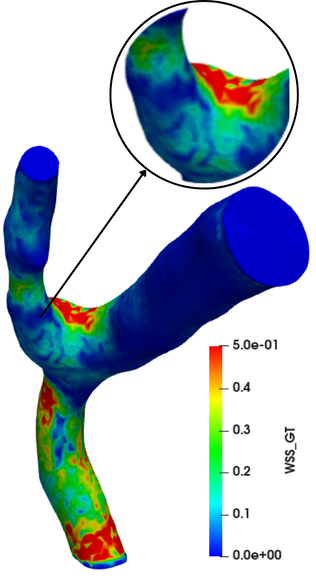} &
			\includegraphics[width=0.18\columnwidth]{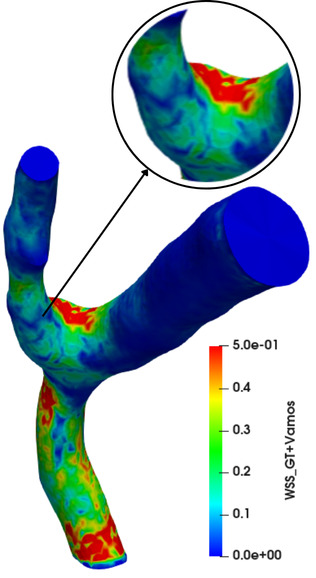} \\[1pt]
			
			\midrule
			
			5 &
			\includegraphics[width=0.18\columnwidth]{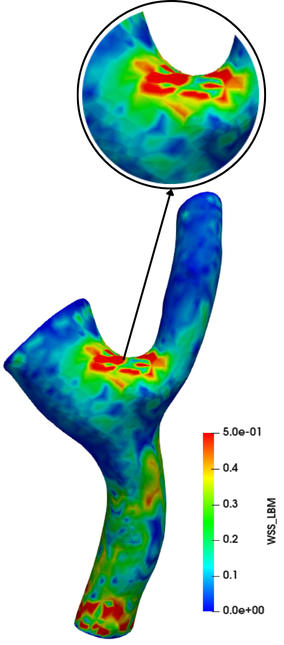} &
			\includegraphics[width=0.18\columnwidth]{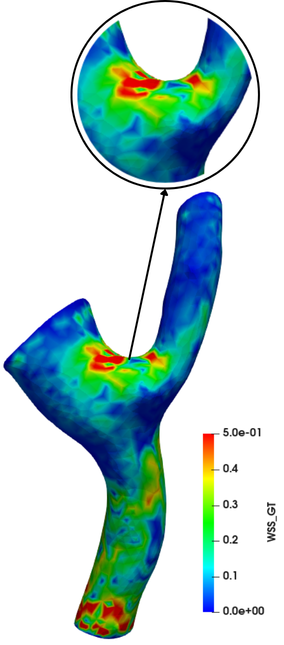} &
			\includegraphics[width=0.18\columnwidth]{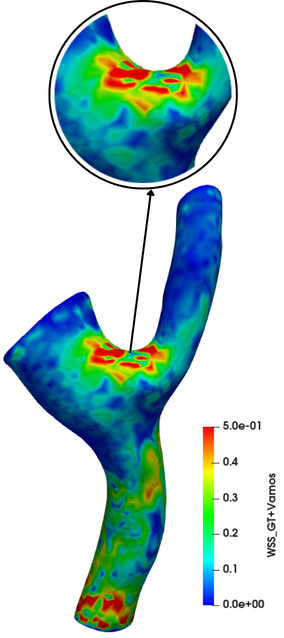} \\[1pt]
			
			\midrule
			
			9 &
			\includegraphics[width=0.18\columnwidth]{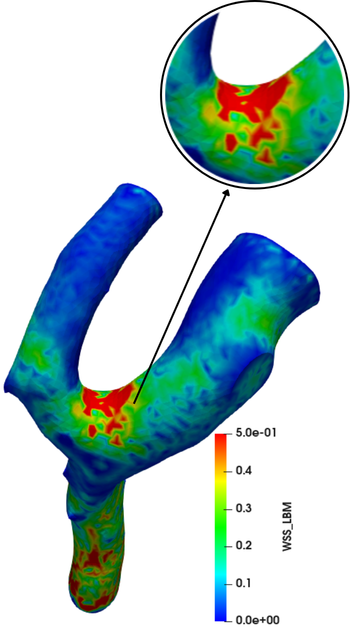} &
			\includegraphics[width=0.18\columnwidth]{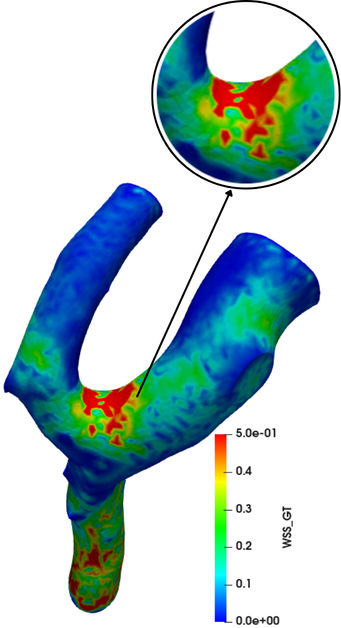} &
			\includegraphics[width=0.18\columnwidth]{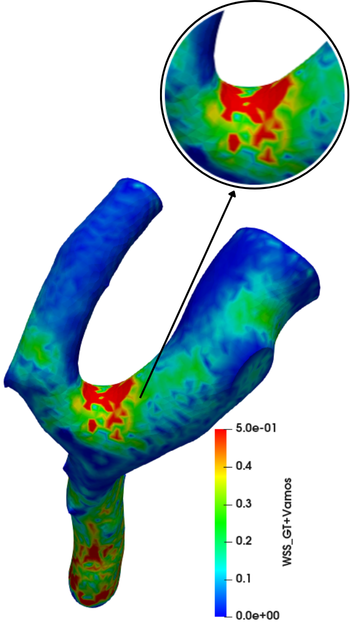} \\
			
			\bottomrule
		\end{tabular}
		
		\vspace{-2mm}
		\caption{Wall shear stress (WSS) comparison across Sample, LBM, GT, and GT+Vamos.}
		\label{fig:wss_comparison_4col}
	\end{figure}

	Figure~\ref{fig:wss_comparison_4col} shows, for three different bifurcations, the results of WSS estimation using LBM (first column), using the GNN trained on ground-truth images (middle column), and when ground-truth images together with VaMos synthetic images are used to train the GNN (right column). 
	Although prediction errors can sometimes be difficult to detect visually, synthetic images nonetheless provide a significant benefit to learning, as shown in Table ~\ref{tab:gt_vamos_comparison}.
	In fact, regardless of the orientation of the bifurcation (LBM simulations data may vary depending on the orientation of the inlet), the VaMos images always improve the estimate, i.e., result in a reduced Absolute Error (AE) as well as in $D_{max}$ and $D_{mean}$ the maximum and mean vertex-wise normed difference.

	\section{Conclusion}
	\label{sec:Conclusion}
	The purpose of this study was to address three objectives: We wanted to propose an efficient implementation of the Lattice Boltzmann Method, use a 3D graph-based neural network to efficiently predict the CFD as estimated by the LBM, and finally, we wanted to investigate whether adding synthetic images of bifurcations could improve the GNN’s performance.
	Our synthetic model offers several advantages: it is not based on generative AI (GAN, diffusion models) and therefore does not require a massive image dataset for training; furthermore, it makes it easy to either add, modify, or even remove an intracranial aneurysm from a dataset, thereby allowing us to adjust a possible imbalance of the various classes composing the training set.
	In this study, we were able to demonstrate that VaMos was fully capable of effectively augmenting datasets of cerebral artery bifurcations for fluid dynamics prediction (WSS calculation) using a GNN. These improvements, achieved using a reduced training dataset, could prove to be very significant when applied to a larger set of images. Furthermore, VaMos could be used to train GNNs on much more realistic arterial configurations.
	
	
	\section{Acknowledgments}
	\label{sec:acknowledgments}
	
	This work was supported by the RHU-ANR project ``eCAN'' \#ANR-23-RHUS-0013, project VaMos4CoDE Prematuration CNRS, and PHC Toubkal 23/162.
	This article was written by hand, and AI was used only to correct grammatical errors and improve sentence structure.
	
	\bibliographystyle{IEEEtran}
	\bibliography{refs}
	
\end{document}